\pdfoutput=1
\documentclass{article}

\usepackage{microtype}
\usepackage{graphicx}
\usepackage{subcaption}
\usepackage{booktabs}
\usepackage{hyperref}

\usepackage[preprint]{icml2026}

\usepackage{amsmath}
\usepackage{amssymb}
\usepackage{mathtools}
\usepackage{amsthm}
\usepackage{xcolor}
\usepackage{colortbl}
\usepackage{pifont}
\usepackage{algorithm}
\usepackage{algorithmic}
\usepackage[capitalize,noabbrev]{cleveref}

\theoremstyle{plain}
\newtheorem{theorem}{Theorem}[section]
\newtheorem{proposition}[theorem]{Proposition}
\newtheorem{lemma}[theorem]{Lemma}
\newtheorem{corollary}[theorem]{Corollary}
\theoremstyle{definition}
\newtheorem{definition}[theorem]{Definition}
\theoremstyle{remark}

\usepackage[textsize=tiny]{todonotes}
\usepackage{tikz}
\usetikzlibrary{arrows.meta}
\definecolor{cGrace}{HTML}{2A78D6}\definecolor{cSCTIS}{HTML}{EB6834}\definecolor{cMuted}{HTML}{52514E}
\definecolor{cLine}{HTML}{B9B8B2}\definecolor{cFill}{HTML}{F4F3EF}
\definecolor{cLag}{HTML}{D98300}\definecolor{cEng}{HTML}{6250D6}\definecolor{cOurs}{HTML}{E9F1FB}
\newcommand{\E}{\mathbb{E}}
\newcommand{\Vocab}{\mathcal{V}}
\newcommand{\Leakset}{\mathcal{L}}
\newcommand{\Leak}{\Lambda}          %
\newcommand{\Lmass}{L}               %
\newcommand{\TV}{\mathrm{TV}}
\newcommand{\KL}{\mathrm{KL}}
\newcommand{\Cov}{\mathrm{Cov}}
\newcommand{\Bias}{\mathrm{Bias}}
\newcommand{\ghat}{\hat g}
\newcommand{\gstar}{g^\star}
\newcommand{\sgd}{\eta}
\newcommand{\pos}[1]{\left(#1\right)_+}
\newcommand{\method}{\textsc{Grace}}
\newcommand{\ours}{\textsc{Grace} (ours)}
\newcommand{\cmark}{\ding{51}}
\newcommand{\xmark}{\ding{55}}
\newcommand{\pmark}{$\circ$}
\newcommand{\oursrow}{\rowcolor{cOurs}}  %
\newcommand{\implication}[1]{\smallskip\noindent\textit{Design implication #1.}}

\icmltitlerunning{Refresh or Reweight? Two Kinds of Training--Inference Mismatch}

\hypersetup{pdfsubject={}}

\begin{document}

\twocolumn[
  \icmltitle{Refresh or Reweight? Two Kinds of Training--Inference Mismatch\texorpdfstring{\\}{ }in LLM Reinforcement Learning}

  \icmlsetsymbol{equal}{*}
  \begin{icmlauthorlist}
    \icmlauthor{Runguo Li}{uiuc}
    \icmlauthor{Dezhen Lu}{tue}
    \icmlauthor{Lingxiang Gao}{csuft}
  \end{icmlauthorlist}
  \icmlaffiliation{uiuc}{University of Illinois Urbana-Champaign, Urbana, IL, USA}
  \icmlaffiliation{tue}{University of T\"ubingen, T\"ubingen, Germany}
  \icmlaffiliation{csuft}{Central South University of Forestry and Technology, Changsha, China}
  \icmlcorrespondingauthor{Runguo Li}{runguol2@illinois.edu}
  \icmlkeywords{reinforcement learning, large language models, off-policy, importance sampling, quantization}
  \vskip 0.3in
]

\printAffiliationsAndNotice{}

\begin{abstract}
Reinforcement learning for large language models draws its rollouts from an inference engine that runs older weights
at lower precision than the trainer, so every update is off-policy. Existing corrections each repair one failure and
expose another: truncated importance sampling slows learning under quantized rollouts, score centering over-sharpens
the policy late in training, and trust regions on the lag need a second forward pass. We show that these failures are
the uncontrolled terms of a single bias decomposition, and that the mismatch behind them has two kinds that call for
different tools: a \emph{lag}, which a weight refresh removes, and an \emph{engine discrepancy}, which survives every
refresh. We prove that every estimator with bounded importance weights has a bias floor set by the \emph{leak}, the
trainer's probability mass above the weight cap, and that the leak at a refresh and its growth afterwards separate the
two kinds online, from the top-$K$ log-probabilities the engine already returns. The resulting method, \method{},
centers every update, refreshes the sampler when the lag part of the leak exceeds a budget, and switches on truncation
when the engine discrepancy grows. Across nine settings that span stale, quantized and asynchronous FP8 and NVFP4
rollouts with Qwen3 models up to 8B parameters, \method{} is the only correction that attains the highest accuracy in
every one. It matches on-policy training with 7--9$\times$ fewer refreshes under a stale sampler, improves on centered
truncated importance sampling by up to 4.4 points under NVFP4 rollouts, and matches the lag-ratio trust region at
11\% lower cost per step.
\end{abstract}

\section{Introduction}
\label{sec:intro}

Reinforcement learning for large language models now runs generation and training on different systems. Rollouts
come from an inference engine that serves low-precision weights and caches and is often several updates behind the
trainer, because asynchronous pipelines and FP8 or 4-bit rollouts are what make training at scale affordable
\citep{fu2025areal,piche2025pipelinerl,liu2025flashrl,huang2025qerl}. The policy that generates the data and the policy
that receives the gradient are therefore different policies, and every update is off-policy.

\begin{figure*}[t]
\centering
\begin{minipage}[b]{0.385\textwidth}\centering
\raisebox{0.13in}{%
\begin{tikzpicture}[x=1cm,y=1cm,font=\sffamily\fontsize{6.4}{7.5}\selectfont,
  sys/.style={draw=cLine,fill=cFill,rounded corners=1.5pt,align=center,inner sep=2.5pt,minimum height=0.74cm,text width=#1},
  kind/.style={draw=#1,fill=#1!9,line width=0.6pt,rounded corners=1.5pt,align=center,inner sep=2.5pt,minimum height=0.84cm,text width=2.15cm},
  tool/.style={draw=cGrace,fill=cGrace!9,line width=0.7pt,rounded corners=1.5pt,align=center,inner sep=2.5pt,minimum height=0.84cm,text width=2.55cm},
  arr/.style={-{Stealth[length=3.5pt]},draw=cMuted,line width=0.5pt},
  lab/.style={font=\sffamily\fontsize{5.2}{6}\selectfont,text=cMuted,align=center,inner sep=1.5pt}]
\node[anchor=west,inner sep=0pt,font=\sffamily\fontsize{7}{8}\selectfont] at (0,3.6) {(a) Two kinds of mismatch, two tools};
\node[sys=1.3cm] (tr) at (0.79,2.92) {\textbf{Trainer}\\$p=\pi_{\theta_t}$};
\node[sys=1.95cm] (en) at (5.42,2.92) {\textbf{Inference engine}\\$q=\textcolor{cEng}{\mathcal E}(\theta_{\textcolor{cLag}{t-k}})$};
\draw[arr] ([yshift=4pt]tr.east) -- node[lab,above]{refresh (copy weights)} ([yshift=4pt]en.west);
\draw[arr] ([yshift=-4pt]en.west) -- node[lab,below]{samples, top-$K$ log-probs} ([yshift=-4pt]tr.east);
\node[kind=cLag] (lag) at (1.22,1.72) {\textbf{\textcolor{cLag}{Lag}}\\the engine holds old weights};
\node[kind=cEng] (eng) at (1.22,0.55) {\textbf{\textcolor{cEng}{Engine discrepancy}}\\low precision, other kernels};
\node[tool] (t1) at (5.12,1.72) {\textbf{Refresh} when the leak\\has grown by $\tau$};
\node[tool] (t2) at (5.12,0.55) {\textbf{Reweight}: center,\\truncate once it grows};
\draw[arr] (lag.east) -- node[lab,above]{a refresh\\removes it} (t1.west);
\draw[arr] (eng.east) -- node[lab,above]{survives\\every refresh} (t2.west);
\node[font=\sffamily\fontsize{5.6}{6.5}\selectfont\bfseries,text=cGrace,anchor=south] at (5.12,2.18) {\method{} (ours)};
\end{tikzpicture}}
\end{minipage}\hfill
\begin{minipage}[b]{0.295\textwidth}\centering
\includegraphics[width=\linewidth]{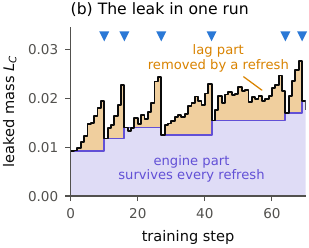}
\end{minipage}\hfill
\begin{minipage}[b]{0.305\textwidth}\centering
\includegraphics[width=\linewidth]{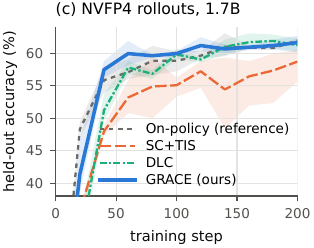}
\end{minipage}
\caption{Refresh or reweight? (a) The sampler differs from the trainer through a lag, which a refresh removes, and an
engine discrepancy, which survives every refresh; \method{} assigns one tool to each. (b) The leaked mass separates
the two on data already in hand: its value at a refresh ($\blacktriangledown$) is the engine part, and its growth
since then is the lag part (5-bit sampler under \method{}). (c) With asynchronous NVFP4 rollouts on MATH, \method{}
tracks on-policy training (mean and range of three seeds).}
\label{fig:teaser}
\end{figure*}

A sequence of corrections has been proposed for this mismatch, and each one repairs one failure while exposing
another. Uncorrected policy gradient collapses in a feedback loop between the divergence and the gradient norm. Truncated importance sampling
\citep{yao2025offpolicy} prevents the collapse but slows learning under a quantized sampler. Score centering
\citep{marek2026score} learns fastest early, yet over a long run it over-sharpens the trainer until the divergence
explodes. A KL penalty toward the sampler \citep{rsc2026} anchors the trainer to the sampler's errors when the sampler
is a degraded copy of the trainer, as strongly as its coefficient allows. A trust region on the lag ratio \citep{li2026origin} handles the lag at the price
of a second forward pass and a stored copy of the old policy. Practitioners are left with a list of remedies and no
rule for choosing among them.

This paper supplies the rule. The failures above are the uncontrolled terms of a single decomposition of the
estimator bias, and the mismatch that drives them comes in two kinds (\cref{fig:teaser}a). The \emph{lag} arises
because the engine runs older weights, and copying the current weights to the engine, a \emph{refresh}, removes it.
The \emph{engine discrepancy} arises because the same weights produce a different distribution at low precision; it
survives every refresh, and reweighting is the only correction available for it. The question a pipeline faces at
every step is which of the two it is looking at: \emph{refresh or reweight?}

Our central finding is that this question has an answer that costs nothing to compute. Every estimator with bounded
importance weights has a bias floor set by the \emph{leak}, the trainer's probability mass above the weight cap, and
the leak splits along the two kinds of mismatch: its value right after a refresh is the engine part, and its growth
since then is bounded by the lag (\cref{fig:teaser}b). Both follow from the top-$K$ log-probabilities that the
engine already returns and the logits that the trainer already computes.

\paragraph{Contributions.}
\begin{itemize}
\item \textbf{One decomposition for all known failures.} We write the bias of token-level off-policy estimators,
from plain policy gradient to lag-ratio trust regions, as five terms (\cref{thm:decomp}). Each reported failure is
the term that the estimator leaves in place.
\item \textbf{An irreducible and observable floor.} Under importance weights bounded by $C$, the worst-case bias is
at least the leak $\Leak_C$, and truncation attains it (\cref{thm:leak}). A refresh resets the lag part of the leak
and leaves the engine part (\cref{lem:split}), so the two kinds of mismatch are separately measurable in training.
\item \textbf{Opposite entropy biases.} Centering alone sharpens the trainer at first order in the mismatch;
truncation cancels this term and leaves a flattening bias bounded by the leak (\cref{prop:entropy}).
\item \textbf{\method{} (ours).} One component per term: centering at every step, a refresh when the lag part of the
leak exceeds a budget, and truncation once the engine discrepancy has grown, with no extra forward pass and no copy
of the old policy.
\end{itemize}

On nine settings, from stale and quantized samplers to asynchronous FP8 and NVFP4 training of Qwen3 models up to 8B
parameters on MATH, \method{} attains the highest accuracy among all corrections in every one, while each existing
correction falls more than ten points behind in at least one. It matches on-policy accuracy with 7--9$\times$ fewer
refreshes under a stale sampler, and under NVFP4 rollouts it matches the lag-ratio trust region at 11\% lower cost
per step (\cref{fig:teaser}c).

\section{One Family of Off-Policy Estimators}
\label{sec:setup}

\paragraph{Sampler and trainer.}
A prompt $x$ is answered by a response $y_{1:T}$ drawn token by token from a \emph{sampler}, the policy served by the
inference engine. Gradients are computed by a \emph{trainer}, the policy with the parameters $\theta$ being updated.
At a prefix $h_t=(x,y_{<t})$ we write $q(\cdot\mid h_t)$ for the sampler's next-token distribution and
$p(\cdot\mid h_t)=\pi_\theta(\cdot\mid h_t)$ for the trainer's, and drop $h_t$ when the prefix is fixed. The two differ
for two reasons \citep{li2026origin}. The sampler may run weights from an earlier step, because generation and
training overlap; this is the \emph{lag}. The engine also maps the same weights to a different distribution, because
it runs quantized weights, a low-precision KV cache and different kernels; this is the \emph{engine discrepancy}. Writing $\mathcal E$ for the map from weights to the engine's distribution, the sampler
at step $t$ is $q=\mathcal E(\theta_{t-k})$, where $k$ counts the steps since the last \emph{refresh}, the
transfer of trainer weights to the engine.

\paragraph{The estimator family.}
Let $w_v=p_v/q_v$ be the importance ratio of token $v$ and $s_v=\nabla_\theta\log p_v$ its score. A sampled token $y$
receives an advantage $A$, for example the group-normalized reward of GRPO \citep{shao2024deepseekmath}. The
token-level estimators in use share one form,
\begin{equation}
  \ghat_{f,c} \;=\; (A-b)\,\big[\,f(w_y)\,s_y \;-\; c\,\E_{v\sim q}[f(w_v)\,s_v]\,\big],
  \label{eq:family}
\end{equation}
with a weight function $f$, a baseline $b$ and a centering switch $c\in\{0,1\}$. Plain policy gradient uses $f\equiv1$ and $c=0$.
Truncated importance sampling \citep[TIS;][]{yao2025offpolicy} uses $f=\min(w,C)$, and masked variants
\citep{ling2025icepop} set $f=w\,\mathbb 1\{w\le C\}$. Score centering \citep[SC;][]{marek2026score} uses
$f\equiv1$ and $c=1$: it subtracts the sampler's expected score, computed from the engine's top-$K$
log-probabilities. Its composition with truncation, SC+TIS, uses $f=\min(w,C)$ and $c=1$. Two further methods
control how far the trainer moves. The lag-ratio trust region of \citet{li2026origin}, which we call DLC, clips the
ratio $p/p_{\mathrm{old}}$ between the trainer and its copy at the last refresh, centers the engine discrepancy, and
refreshes when the effective sample size of the lag ratio drops. Regularized score centering
\citep[RSC;][]{rsc2026} adds a penalty $\beta\,\KL(p\,\|\,q)$ toward the sampler. \Cref{tab:taxonomy} previews the
outcome of the analysis: which part of the error each of these methods controls.

\paragraph{Target.}
The on-policy gradient at a prefix is $\gstar=\E_{v\sim p}[a_v\,s_v]$, where $a_v$ is the expected return after
emitting $v$. We measure every estimator by its bias $\E[\ghat]-\gstar$, first at a single prefix and then over whole
responses.

\begin{table}[t]
\centering
\caption{Which part of the error each estimator controls (\cmark: removed; \pmark: reduced to the leak floor or
restrained; \xmark: left in place). \emph{Lag}: the lag part of the leak (\cref{lem:split}). \emph{Engine}: the entropy
bias of the engine discrepancy (\cref{prop:entropy}). Only \method{} has no uncontrolled term and no extra cost.}
\label{tab:taxonomy}
\small
\setlength{\tabcolsep}{3.5pt}
\begin{tabular}{@{}lcccccc@{}}
\toprule
 & Drift & Trunc. & Lag & Engine & Extra & Old \\
 & (I) & gap (II) &  &  & forward & copy \\
\midrule
PG                         & \xmark & \xmark & \xmark & \xmark & no  & no  \\
TIS / MIS                  & \xmark & \pmark & \xmark & \pmark & no  & no  \\
SC                         & \cmark & \xmark & \xmark & \xmark & no  & no  \\
SC+TIS                     & \cmark & \pmark & \xmark & \pmark & no  & no  \\
RSC+TIS                    & \cmark & \pmark & \pmark & \xmark & no  & no  \\
DLC                        & \cmark & \xmark & \cmark & \xmark & yes & yes \\
\midrule
\oursrow\textbf{\ours}             & \cmark & \pmark & \cmark & \pmark & no  & no  \\
\bottomrule
\end{tabular}
\end{table}

\section{Where the Bias Comes From}
\label{sec:theory}

This section asks where the bias of \cref{eq:family} comes from, how much of it reweighting can remove, and what a
refresh removes. Each answer ends in a design implication, and \cref{sec:method} assembles the four implications
into \method{}. Proofs are in \cref{app:proofs}.

\subsection{Five terms}
\label{sec:decomp}

Fix a prefix with sampler $q$, support $S=\{v:q_v>0\}$ and trainer $p$. Let $\mu=\E_q[a]$ be the sampler's value of
the prefix and $\delta_v=a_v-\mu$ the advantage of token $v$ under the sampler.

\begin{theorem}[Decomposition]
\label{thm:decomp}
At a single prefix, the bias of \cref{eq:family} is
\begin{align*}
\E[\ghat_{f,c}]-\gstar
 = {}&\underbrace{(1-c)(\mu-b)\,\E_q[f(w)s]}_{\text{I: drift}}\\
 &+ \underbrace{\E_q\big[(f(w)-w)\,\delta\,s\big]}_{\text{II: truncation gap}}
 \underbrace{-\textstyle\sum_{v\notin S}p_v\,\delta_v\,s_v}_{\text{III: support gap}} .
\end{align*}
Over a whole response two terms are added: the shift of the prefix distribution from $q$ to $p$ (IV) and the shift of
the continuation values from $q$ to $p$ (V). Both are bounded by $O(T^2\varepsilon)$, where
$\varepsilon=\sup_h\TV\big(q(\cdot\mid h),p(\cdot\mid h)\big)$.
\end{theorem}

Each term has a direct reading. Drift is the bias that a mismatched baseline creates; centering ($c=1$) removes it for every baseline $b$, so SC
acts as the oracle prefix baseline $b=\mu$. Without centering the bias is affine in $b$, which corrects the
approximation used for off-policy baselines in \citet{otb2026}. The truncation gap
is what bounded weights give up relative to exact importance weights, and the support gap is the mass the sampler
never proposes. Prefix and continuation shift are untouched by any per-token correction. With $f\equiv1$ and $c=1$ the five terms reduce to the decomposition of
\citet{li2026origin}; the general form assigns every estimator of \cref{sec:setup} its own uncontrolled term
(\cref{tab:taxonomy}).

\implication{1} Centering removes the drift for every baseline at no cost, so every update should be centered. The
two sequence-level terms shrink only with the distance between sampler and trainer, which a refresh resets.

The truncation gap depends on the unknown values $\delta$ and cannot be computed directly. Part of it, however,
cannot be removed by any reweighting with bounded weights, and this part is a quantity the engine lets us compute.

\subsection{An irreducible floor that the engine reveals}
\label{sec:leak}

\begin{definition}[Leak]
\label[definition]{def:leak}
For a cap $C\ge1$, the \emph{leak set} is $\Leakset=\{v:p_v>Cq_v\}$, the \emph{leaked mass} is
$\Lmass_C=\sum_v\pos{p_v-Cq_v}$, and for a direction $e$ the \emph{leak} is
$\Leak_C(e)=\sum_v\pos{p_v-Cq_v}\,|e^\top s_v|$.
\end{definition}

\begin{theorem}[Leak floor]
\label{thm:leak}
Consider centered estimators ($c=1$) with weights in $[0,C]$ and values with $|\delta_v|\le D$ and $\E_q[\delta]=0$.
\begin{enumerate}
\item Truncated weights $f=\min(w,C)$ with $C\ge2$ attain the leak: their worst-case bias along $e$ equals
  $D\,\Leak_C(e)$.
\item Every weight function $f:\Vocab\to[0,C]$ has worst-case bias along $e$ at least
  $D\,\big[\Leak_C(e)-C\,q(\Leakset)\max_v|e^\top s_v|\big]$ when $q(\Leakset)<\tfrac12$.
\item As $C\to\infty$, $\Leak_C(e)$ decreases to the support gap $\sum_{v\notin S}p_v|e^\top s_v|$.
\end{enumerate}
\end{theorem}

Truncation therefore pays exactly the leak, and no estimator with the same weight bound does materially better: the
slack $C\,q(\Leakset)$ vanishes when the leaked tokens are strongly under-sampled, which is the regime where leaks
arise. The floor is the product of the spread $D$ of the values, set by the task, and the leak $\Leak_C$, set by
$p$ and $q$ alone. The engine returns the sampler's top-$K$ log-probabilities at every
sampled position; together with the trainer's logits from the same forward pass, they give the leaked mass on the
top-$K$ tokens exactly and a lower bound on the rest (\cref{app:tail}). The floor is thus observable at every step.

\begin{corollary}[When truncation is exact]
\label[corollary]{cor:exact}
Truncated importance sampling is unbiased at a prefix for all values $\delta$ if and only if $p\le Cq$ on $\Vocab$,
that is, $\Lmass_C=0$. Moreover $\Lmass_C\le\TV(p,q)\le\sqrt{\KL(p\|q)/2}$, and likewise with $\KL(q\|p)$.
\end{corollary}

KL and total-variation trust regions, such as the penalty of RSC, therefore bound the leak, but they also restrict
movement inside the band $w\le C$, where truncation is already exact. The weakest condition that makes the bounded
estimator exact is $\Lmass_C=0$.

\implication{2} No choice of bounded weights goes below the leak, so the leak is the quantity to monitor: it is the
exact price of truncation, and it is free to compute.

\begin{figure}[t]
\centering
\includegraphics[width=\columnwidth]{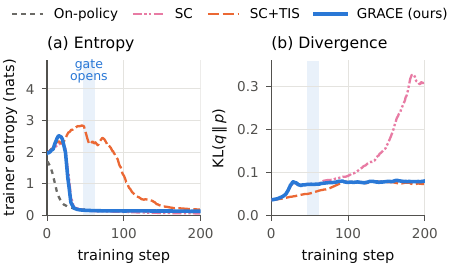}
\caption{Centering sharpens, truncation flattens (NVFP4-Async, 1.7B, mean of three seeds). (a) SC+TIS raises the
trainer's entropy for about 50 steps before it falls; under SC and \method{} it falls within 30 steps. (b) The divergence of SC from the sampler triples late in training; \method{} follows SC until its gate
opens (shaded) and stays flat afterwards.}
\label{fig:signals}
\end{figure}

\subsection{Centering sharpens, truncation flattens}
\label{sec:entropy}

The two corrections bias the trainer's entropy in opposite directions. Work in logit space at one prefix, with
entropy $H$ and $u_v=p_v(\log p_v+H)$, so that $\partial H/\partial z_v=-u_v$, and let $\mu_p=\E_p[a]$.

\begin{proposition}[Entropy bias]
\label[proposition]{prop:entropy}
For an SGD step of size $\sgd$, the expected first-order change of entropy, relative to an on-policy step, is
\begin{align*}
\Delta H_{\mathrm{SC}}-\Delta H_{\mathrm{on}}
 &= -\sgd\textstyle\sum_v u_v\,(q_v-p_v)\,\delta_v\\
 &\quad -\sgd\,(\mu_p-\mu)\,\Cov_p(p,\log p),\\
\Delta H_{\mathrm{SC+TIS}}-\Delta H_{\mathrm{on}}
 &= \sgd\textstyle\sum_{v\in\Leakset}\pos{p_v-Cq_v}\,\delta_v\,\sigma_v,
\end{align*}
with $\sigma_v=u_v-\Cov_p(p,\log p)$. The second expression is bounded by $\sgd D\,\Leak_C(\nabla_z H)$.
\end{proposition}

Centering alone carries a bias that is first order in $q-p$. Since $\Cov_p(p,\log p)\ge0$, its second part sharpens
whenever the trainer's value exceeds the sampler's ($\mu_p>\mu$). The first part can oppose it, and the sum is negative once the trainer concentrates on its
preferred tokens (\cref{app:proofs}): SC then sharpens faster than on-policy learning. Truncation cancels this bias
exactly on the band and leaves only the leak set. Under a flatter sampler the leaked tokens are among the trainer's
most probable ones, and when they carry positive advantage the remaining term is positive: SC+TIS stays flatter and
learns more slowly.

Both biases cost accuracy (\cref{fig:signals}). Sharpening feeds back into the mismatch, since a sharper trainer
moves further from a flatter sampler and the first-order term grows with $q-p$. Flattening slows learning by an
amount set by the leak. Estimators that treat the engine discrepancy by centering alone inherit the first-order bias:
without lag, the lag ratio of DLC is one and DLC coincides with SC.

\implication{3} Centering alone is the faster estimator while the mismatch is small, and truncation is the safer one
once it is large. The estimator should switch from the first to the second as the mismatch grows.

\subsection{What a refresh removes}
\label{sec:refresh}

A refresh replaces the sampler's weights by the trainer's but leaves the engine's map $\mathcal E$ unchanged. The
leaked mass splits accordingly.

\begin{lemma}[Leak splitting]
\label[lemma]{lem:split}
For distributions $p,r,q$ and caps $C_1,C_2\ge1$,
$\Lmass_{C_1C_2}(p,q)\le\Lmass_{C_1}(p,r)+C_1\,\Lmass_{C_2}(r,q)$. In particular, with $r=p_{\mathrm{old}}$ the trainer
at the last refresh and $q=\mathcal E(p_{\mathrm{old}})$,
\begin{equation*}
\Lmass_C(p,q)\;\le\;\underbrace{\TV(p,p_{\mathrm{old}})}_{\text{lag}}\;+\;
\underbrace{\Lmass_C(p_{\mathrm{old}},\mathcal E(p_{\mathrm{old}}))}_{\text{engine}} .
\end{equation*}
\end{lemma}

At a refresh the lag term is zero, so the leaked mass measured right after a refresh is the engine part alone; no
refresh can lower it. The growth of the leaked mass since the last refresh is bounded by the lag, so a rise in that
growth always means that the trainer has moved away from the sampler's weights, never that the engine is imprecise.
Training runs behave as the lemma predicts (\cref{fig:teaser}b). With a frozen full-precision sampler the leaked mass
returns to zero at every refresh and grows in between. With a 5-bit sampler it is positive at every refresh and
doubles over 200 steps as the trainer sharpens.

\implication{4} The leak says which tool is needed. Its growth since the last refresh is the part a refresh removes,
so it should trigger refreshes. Its value at a refresh is the floor of \cref{thm:leak} for the engine discrepancy,
where the choice between centering and truncation decides whether the trainer over-sharpens or under-learns.

\section{\method: Gated Refresh And Centered Estimation}
\label{sec:method}

\method{} assigns each part of the bias to the one tool that removes it, and all of its signals come from the
forward pass that computes the gradient.

\paragraph{Center every update (Implication 1).}
Every update is centered ($c=1$ in \cref{eq:family}), which removes the drift term for any baseline
(\cref{thm:decomp}). The centering expectation is computed from the sampler's top-$K$ log-probabilities, with the
rest of the vocabulary treated as one aggregated token (\cref{app:tail}).

\paragraph{Refresh when the lag leaks (Implications 2 and 4).}
At every step \method{} records the leaked mass $\hat\Lmass_t$, averaged over the sampled positions of the batch, and
its value $\hat\Lmass_{t_0}$ at the last refresh $t_0$. It refreshes the sampler when
\begin{equation}
\hat\Lmass_t-\hat\Lmass_{t_0}\;>\;\tau .
\label{eq:trigger}
\end{equation}
By \cref{lem:split}, the left side is bounded by the lag $\TV(p,p_{\mathrm{old}})$. The trigger therefore responds to
the trainer moving away from the sampler and ignores the engine discrepancy, which a refresh could not remove. The
threshold $\tau$ is a budget on the part of the leak that refreshing removes. A fixed schedule encodes a guess about
how fast the trainer moves; the budget measures it, so the trigger fires more often under a larger learning rate.

\paragraph{Truncate once the engine discrepancy grows (Implications 3 and 4).}
\method{} starts from plain centering, $f\equiv1$, and switches to $f=\min(w,C)$ once two conditions hold. First, an
engine discrepancy exists. Right after a refresh the lag is zero, so by \cref{lem:split} the divergence
$\kappa=\KL(q\|p)$ measured at a refresh step is the engine part alone, and the condition holds once it exceeds a small
floor $\kappa_0$. Under pure lag it never does: the gate stays closed and refreshes do all the work. Second, the
mismatch has grown: an exponential moving average $\bar\kappa$ of the divergence over all steps exceeds $r$ times its
first value. The average runs over all steps because the sharpening term of \cref{prop:entropy} is first order in the
whole mismatch, lag included. Early in training the sharpening term is small and centering alone learns fastest. As
the trainer sharpens, the engine discrepancy and the sharpening term grow with it, and truncation takes over: it
cancels the first-order term and leaves a residual bounded by the leak. The gate opens once and stays open.

\begin{algorithm}[t]
\caption{One training step of \method{}.}
\label{alg:grace}
\begin{algorithmic}[1]
\REQUIRE trainer $\pi_\theta$, engine sampler $q$, leak budget $\tau$, gate ratio $r$, floor $\kappa_0$, cap $C$
\STATE \textbf{if} a refresh was requested \textbf{then} copy $\theta$ to the engine; $t_0\gets t$
\STATE sample a batch from $q$ with top-$K$ log-probabilities
\STATE compute $w$, $\hat\Lmass_t$ and $\hat\kappa_t=\KL(q\|p)$ from the trainer's forward pass
\STATE $f\gets\min(w,C)$ if the gate is open, else $f\gets1$
\STATE update $\theta$ with the centered estimator \cref{eq:family}, $c=1$
\STATE \textbf{if} $t=t_0$ \textbf{then} $\hat\Lmass_{t_0}\gets\hat\Lmass_t$; mark the engine discrepancy as seen if $\hat\kappa_t>\kappa_0$
\STATE update $\bar\kappa$ with $\hat\kappa_t$; open the gate if the engine discrepancy was seen and $\bar\kappa>r\,\bar\kappa_{\mathrm{first}}$
\STATE request a refresh if $\hat\Lmass_t-\hat\Lmass_{t_0}>\tau$
\end{algorithmic}
\end{algorithm}

\paragraph{Cost.}
\method{} adds no forward pass and keeps no copy of the old policy (\cref{alg:grace}): the leaked mass and the
divergence come from the same top-$K$ quantities as centering. DLC, the one baseline that also separates the lag
from the engine discrepancy, needs a second forward pass through the policy at the last refresh and the memory to
hold it, which costs 8--20\% per step on our hardware.

\paragraph{Hyperparameters.}
We use $r=2$, $\kappa_0=0.01$ and $C=2$ in every experiment. The accuracy changes by about one point over
$r\in\{1.5,2,3\}$, and the floor only has to separate a full-precision sampler from a low-precision one, which it
does with a wide margin (\cref{app:settings,app:ablations}). The leak budget $\tau$ is the one knob left to the user:
it trades refreshes for accuracy along the curve of \cref{fig:frontier}, and we set it once per model size.

\section{Experiments}
\label{sec:exp}

The experiments answer four questions. \textbf{Q1:} Is \method{} the best correction under each kind of mismatch
and at scale? \textbf{Q2:} Does each component remove the term it targets? \textbf{Q3:} Does the decomposition
predict how existing corrections fail? \textbf{Q4:} What does the correction cost?

\subsection{Setup}
\label{sec:exp-setup}

\paragraph{Mismatch settings.}
The settings first isolate each kind of mismatch and then combine them, as the leak rows of \cref{tab:main} show.
\emph{Stale-64} freezes a full-precision sampler for 64 steps unless a method refreshes it, so the mismatch is pure
lag. \emph{Quantized} runs the sampler with 5-bit round-to-nearest weights and refreshes it at every step, so the
mismatch is pure engine discrepancy. \emph{Quantized + lag} combines the two, with a refresh every 8 steps or a
frozen sampler. These three use the Countdown arithmetic task with Qwen3-0.6B and Qwen3-1.7B. \emph{FP8-Async} and
\emph{NVFP4-Async} reproduce a deployed pipeline: FP8 or NVFP4 weights with an FP8 KV cache in the engine and a lag
of three updates, training Qwen3 base models of 1.7B, 4B and 8B parameters with a verifiable reward on MATH
\citep{hendrycks2021math}. Their refresh schedule belongs to the pipeline, so \method{} runs there as centering with
the gate. \Cref{app:settings} gives all hyperparameters.

\paragraph{Methods and protocol.}
We compare the estimators of \cref{sec:setup} (PG, TIS, SC, SC+TIS, RSC+TIS and DLC), SC+TIS refreshed on a fixed
schedule, and on-policy training with a full-precision sampler as a reference.
All methods share the trainer, the data order, the batch of 64 prompts with 8 samples each, plain SGD and the cap
$C=2$. Each configuration runs four seeds (three for MATH at 1.7B and 4B). We report the mean held-out accuracy over
the second half of training. Code, configurations and the
per-step logs behind every table and figure will be released.

\subsection{Q1: \method{} is the best correction in all nine settings}
\label{sec:main}

\begin{table*}[t]
\centering
\caption{Held-out accuracy (\%) over the second half of training (mean $\pm$ s.d.\ over seeds; at 8B the median of
four seeds with the lowest and highest, as one early-sharpening seed of \method{} pulls its mean down, \cref{tab:8b}).
Top rows: engine and lag parts of the leaked mass ($\times10^{-2}$, \cref{tab:calib}). Bold: best correction per
column. ``Collapse'': below 6\% in every seed. \emph{Worst gap}: largest distance to the best correction over the
columns a method was run in. ``+\,trigger'', ``Sched.'': SC+TIS refreshed by the trigger of \method{} or on a fixed
schedule; RSC+TIS at two penalty coefficients $\beta$ (\cref{app:settings}).}
\label{tab:main}
\small
\setlength{\tabcolsep}{3.1pt}
\begin{tabular}{@{}lcccccccccc@{}}
\toprule
 & \multicolumn{2}{c}{Stale-64} & Quantized & \multicolumn{2}{c}{Quantized + lag} & FP8-Async & \multicolumn{3}{c}{NVFP4-Async} & Worst \\
\cmidrule(lr){2-3}\cmidrule(lr){5-6}\cmidrule(lr){8-10}
 & 0.6B & 1.7B & 0.6B & lag 8 & frozen & 1.7B & 1.7B & 4B & 8B & gap \\
\midrule
\textcolor{cEng}{Engine part of the leak} & \textcolor{cEng}{0.0} & \textcolor{cEng}{0.0} & \textcolor{cEng}{1.1} & \textcolor{cEng}{1.1} & \textcolor{cEng}{0.9} & \textcolor{cEng}{$<$0.1} & \textcolor{cEng}{0.8} & \textcolor{cEng}{0.4} & \textcolor{cEng}{0.5} & \\
\textcolor{cLag}{Lag part of the leak} & \textcolor{cLag}{4.3} & \textcolor{cLag}{4.5} & \textcolor{cLag}{0.0} & \textcolor{cLag}{0.2} & \textcolor{cLag}{3.1} & \textcolor{cLag}{0.0} & \textcolor{cLag}{0.0} & \textcolor{cLag}{0.0} & \textcolor{cLag}{0.0} & \\
\midrule
On-policy (reference) & 66.0{\scriptsize$\pm$1.0} & 72.1{\scriptsize$\pm$1.1} & 70.8{\scriptsize$\pm$0.2} & -- & -- & 60.5{\scriptsize$\pm$0.4} & 60.5{\scriptsize$\pm$0.4} & 75.5{\scriptsize$\pm$0.6} & 75.9{\scriptsize$_{75.3}^{77.2}$} & -- \\
\midrule
PG       & collapse & collapse & collapse & collapse & collapse & collapse & collapse & collapse & collapse & collapse \\
TIS      & 11.7{\scriptsize$\pm$1.7} & collapse & collapse & collapse & collapse & 59.2{\scriptsize$\pm$0.9} & 57.6{\scriptsize$\pm$1.0} & -- & -- & collapse \\
SC       & 33.1{\scriptsize$\pm$15.8} & 28.7{\scriptsize$\pm$18.0} & 63.6{\scriptsize$\pm$3.0} & 60.6{\scriptsize$\pm$3.7} & 16.8{\scriptsize$\pm$10.2} & -- & 60.8{\scriptsize$\pm$1.9} & -- & -- & 49.8 \\
SC+TIS   & 53.0{\scriptsize$\pm$5.2} & 62.7{\scriptsize$\pm$12.2} & 66.6{\scriptsize$\pm$0.5} & 65.4{\scriptsize$\pm$0.4} & 59.0{\scriptsize$\pm$2.7} & 59.4{\scriptsize$\pm$0.6} & 56.5{\scriptsize$\pm$3.3} & 74.3{\scriptsize$\pm$0.4} & 76.1{\scriptsize$_{75.8}^{76.6}$} & 13.9 \\
\quad + trigger & 62.7{\scriptsize$\pm$1.4} & 69.3{\scriptsize$\pm$1.0} & -- & -- & 64.1{\scriptsize$\pm$5.6} & -- & -- & -- & -- & 4.2 \\
\quad Sched. & 63.0{\scriptsize$\pm$1.2} & 71.4{\scriptsize$\pm$0.2} & -- & -- & -- & -- & -- & -- & -- & 3.9 \\
RSC+TIS, $\beta{=}0.1$  & 36.8{\scriptsize$\pm$2.7} & 58.4{\scriptsize$\pm$0.5} & collapse & collapse & 19.6{\scriptsize$\pm$3.0} & 54.9{\scriptsize$\pm$2.3} & 13.0{\scriptsize$\pm$2.6} & -- & -- & collapse \\
RSC+TIS, $\beta{=}0.01$ & 52.8{\scriptsize$\pm$2.6} & 64.8{\scriptsize$\pm$2.4} & 66.9{\scriptsize$\pm$0.2} & 66.0{\scriptsize$\pm$0.8} & 61.8{\scriptsize$\pm$2.5} & 59.5{\scriptsize$\pm$0.8} & 53.8{\scriptsize$\pm$0.5} & -- & -- & 14.1 \\
DLC      & 52.3{\scriptsize$\pm$2.9} & 66.2{\scriptsize$\pm$3.0} & 62.6{\scriptsize$\pm$2.3} & 60.6{\scriptsize$\pm$1.4} & 60.4{\scriptsize$\pm$1.6} & 59.1{\scriptsize$\pm$0.5} & 60.8{\scriptsize$\pm$0.3} & 75.2{\scriptsize$\pm$0.6} & 76.8{\scriptsize$_{76.4}^{77.1}$} & 14.6 \\
\midrule
\oursrow\textbf{\ours} & \textbf{66.9}{\scriptsize$\pm$1.1} & \textbf{71.6}{\scriptsize$\pm$3.4} & \textbf{67.5}{\scriptsize$\pm$1.0} & \textbf{67.5}{\scriptsize$\pm$1.4} & \textbf{66.6}{\scriptsize$\pm$0.7} & \textbf{59.6}{\scriptsize$\pm$1.2} & \textbf{60.9}{\scriptsize$\pm$0.3} & \textbf{75.9}{\scriptsize$\pm$0.5} & \textbf{77.2}{\scriptsize$_{74.9}^{77.7}$} & \textbf{0.0} \\
\bottomrule
\end{tabular}
\end{table*}

\Cref{tab:main} gives three results. First, \method{} has the highest accuracy among the corrections in all nine
columns and is the only method whose worst gap is zero. Every existing correction is more than ten points behind in
at least one column, and the column in which it fails is the one predicted by the term it leaves in place
(\cref{tab:taxonomy}). Second, with pure lag \method{} reaches on-policy accuracy while refreshing 11 times in
100 steps at 0.6B and 15 times at 1.7B. Third, with NVFP4 rollouts at 1.7B, \method{} improves on SC+TIS by 4.4 points and matches DLC without
DLC's second forward pass.

\begin{figure*}[t]
\centering
\includegraphics[width=\textwidth]{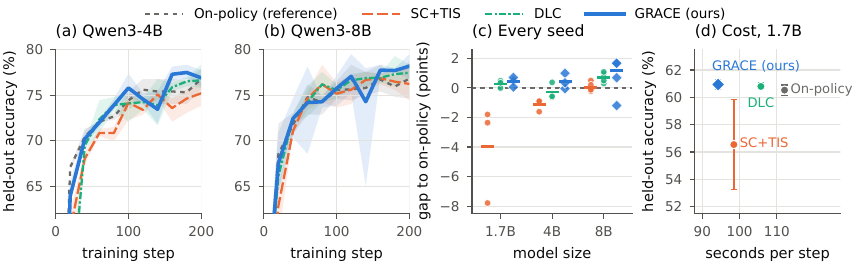}
\caption{\method{} at scale with asynchronous NVFP4 rollouts on MATH. (a, b) Training curves (mean and range over
seeds; 1.7B is in \cref{fig:teaser}c). (c) Second-half accuracy of every seed relative to the on-policy mean; bars
mark the mean (the median at 8B). (d) Accuracy against time per step: \method{} matches DLC and on-policy training at
the lowest cost.}
\label{fig:scale}
\end{figure*}

The result holds as the model grows (\cref{fig:scale}). With FP8 rollouts the mismatch is small, with a divergence
below 0.01, and all corrected methods tie, as the decomposition predicts. At 4B the NVFP4 mismatch is about half as
large as at 1.7B and the methods move closer: \method{} is 1.6 points ahead of SC+TIS, 0.7 ahead of DLC and level with
on-policy training. At 8B its median over four seeds is one point above SC+TIS and half a point above DLC, with the
same mean as DLC and a wider spread across seeds (\cref{fig:scale}c, \cref{tab:8b}, \cref{sec:discussion}). Paired by
seed over all nine settings, \method{} is ahead of SC+TIS on 29 of 33 runs and of DLC on 28 (both $p<10^{-4}$,
\cref{app:sig}). On the four asynchronous columns alone it is 1.7 points above SC+TIS ($p=0.01$) and level with DLC
($+0.3$, $p=0.28$); what separates those two is cost (\cref{sec:cost}).

\subsection{Q2: Each component removes the term it targets}
\label{sec:ablate}

\begin{figure}[t]
\centering
\includegraphics[width=\columnwidth]{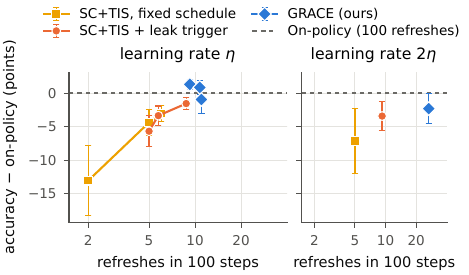}
\caption{Refreshes buy accuracy along one curve, and the leak trigger stays on it when the learning rate changes
(Stale-64, 0.6B; mean and standard deviation of four seeds).}
\label{fig:frontier}
\end{figure}

\paragraph{The refresh trigger removes the lag, and adapts to how fast it grows.}
With the estimator held fixed and an equal number of refreshes, the leak trigger and a fixed schedule reach the same
accuracy: under a frozen sampler the leak grows at a near-constant rate, so a well-chosen schedule refreshes at nearly
the same moments. The difference appears when the rate changes. Doubling the learning rate doubles the refreshes the
trigger requests, and its distance to on-policy training shrinks, whereas the fixed schedule keeps its count and its
distance grows from 4.3 to 7.2 points (\cref{fig:frontier}). The trigger replaces a schedule that must be retuned by
a budget on a measured quantity.

Centering and truncation also trade against refreshes. Without truncation the trainer leaves the sampler faster, so
the same budget triggers more refreshes: \method{} refreshes nine to eleven times in 100 steps for every budget we
tried and is never more than one point below on-policy training. SC+TIS needs its smallest budget to refresh as
often, and at that matched count it is 2.9 points below \method{}. With a frozen 5-bit sampler, where both kinds of
mismatch are present, the gate adds 2.5 points over SC+TIS with the same trigger.

\paragraph{The gate keeps the speed of centering and removes its late failure.}
Removing the gate leaves centering alone. On NVFP4 rollouts SC learns fastest of all corrections during the first 80
steps. Its divergence from the sampler then triples (\cref{fig:signals}b), and two of its three runs lose about five
points in the last 40 steps (\cref{fig:mech}b). \method{} follows SC until the mismatch has doubled, between steps
47 and 62 in all three runs, and its divergence stays flat afterwards. Opening the gate from the start gives SC+TIS,
whose entropy rises for the first 40--60 steps (\cref{fig:signals}a) and whose learning is slowest.

\paragraph{The gate needs both of its conditions.}
Driving the gate by the divergence at refresh steps alone opens it too late when refreshes are rare: with a frozen
5-bit sampler it switches 8--22 steps later than \method{} and loses 3.1 points. Driving it by the all-step
divergence alone opens it within two steps under pure lag, where the divergence starts near zero, so \method{}
becomes SC+TIS with the trigger, which is 4.2 points lower on Stale-64 at the same budget. Checking for an engine
discrepancy first keeps the gate closed under pure lag and leaves its timing unchanged elsewhere. Two further seeds
per setting, run after the rule was fixed, confirm it in all four pairs (\cref{app:ablations}).

\paragraph{Raising the cap removes the flattening, but not the gap.}
\Cref{prop:entropy} attributes the early entropy rise of SC+TIS to the leak, which shrinks as the cap grows. With
$C=4$ the entropy indeed decreases from the first step (\cref{fig:mech}a). The larger cap improves SC+TIS by 1.9
points on NVFP4 rollouts, and it stays 2.5 points below \method{}: starting from plain centering is what closes the
gap.

\subsection{Q3: The decomposition predicts how existing corrections fail}
\label{sec:failures}

\begin{figure}[t]
\centering
\includegraphics[width=\columnwidth]{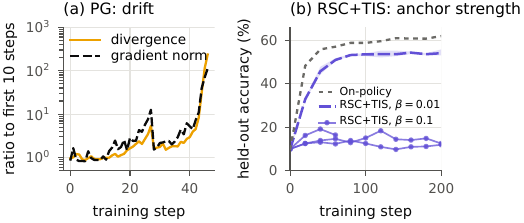}
\caption{The two failures not shown in \cref{fig:signals} (NVFP4-Async, 1.7B). (a) PG: divergence and gradient norm
amplify each other until the collapse (one run). (b) RSC+TIS: at $\beta=0.1$ no seed rises above 20\%; at $\beta=0.01$ (three seeds) it
levels off below on-policy training.}
\label{fig:failures}
\end{figure}

Each failure shows its signature in the quantity the theory names (\cref{fig:signals,fig:failures}).
\emph{Drift.} Uncorrected PG collapses in all six 1.7B runs on the two asynchronous MATH settings (one recovers to
33\% at the last evaluation). In five of them the divergence between sampler and trainer first grows slowly, then
rises together with the gradient norm until accuracy falls to zero, as expected when the drift term of
\cref{thm:decomp} feeds on itself; the sixth collapses within 40 steps while the divergence is still small. \emph{Flattening.} TIS and SC+TIS raise the entropy under a quantized sampler, the leak
term of \cref{prop:entropy}. \emph{Sharpening.} SC ends with half the entropy of on-policy training while its
divergence from the sampler triples, the first-order term of the same proposition. \emph{Anchoring.} At $\beta=0.1$
RSC+TIS barely learns with NVFP4 rollouts: its penalty ties the trainer to a fixed degraded copy of itself
(\cref{app:anchor}). The anchor loosens as $\beta$ falls: at $\beta=0.01$ RSC+TIS learns, but its entropy rises after
80 steps, as the penalty's entropy term predicts, and it ends 7 points below \method{}.

\subsection{Q4: Cost}
\label{sec:cost}

\method{} adds nothing to the cost of plain centering (\cref{fig:scale}d). On NVFP4-Async at 1.7B one step takes 94
seconds for \method{}, 98 for SC+TIS, 106 for DLC, which also needs a second forward pass and an old policy in memory,
and 112 for on-policy training with a full-precision sampler. \method{} thus reaches the accuracy of DLC at
11\% lower cost per step and that of on-policy training at 16\% lower cost. At equal wall-clock time it is one point
above on-policy training (\cref{app:walltime}).

\section{Related Work}
\label{sec:related}

\paragraph{Sources of mismatch.}
Asynchronous pipelines overlap generation and training and accept a bounded lag
\citep{noukhovitch2025asynchronous,fu2025areal,piche2025pipelinerl,li2026staleness}; low-precision engines serve FP8 or
4-bit weights and caches to cut generation cost \citep{liu2025flashrl,huang2025qerl,wang2026trace,park2026kv4rl}.
\citet{li2026origin} split the resulting mismatch into a numerical discrepancy and a policy lag, and
\citet{zhong2026diagnosing} measure it against a zero-mismatch reference. We start from this split and add what it
lacks: a bias floor, and a statistic on the sampler's own samples that tells the two parts apart during training.

\paragraph{Reweighting and centering.}
Truncated \citep{yao2025offpolicy}, masked \citep{ling2025icepop} and otherwise shaped importance weights
\citep{yu2026rethinking,zheng2025m2po} decide how much a token counts from its ratio alone, as V-trace and Retrace do
for value learning \citep{espeholt2018impala,munos2016retrace}; \cref{thm:leak} bounds how much of the truncation gap
any of them can remove. Score centering removes the drift caused by the mismatch \citep{marek2026score}.
\citet{hanhu2026baselines} show that token-level truncated weights require centering, \citet{otb2026} derive
variance-optimal token baselines, and \citet{wang2026signlaw} give the sign of the entropy drift under truncated and
tempered samplers; \cref{prop:entropy} adds its magnitude.

\paragraph{Trust regions.}
Clipped surrogate objectives \citep{schulman2017ppo}, their decoupled form for stale data
\citep{hilton2022batch}, exact-KL prefix clipping \citep{li2026epic} and trust-region methods for language models
\citep{becker2026troll} limit how far the trainer moves. DLC applies such a region to the lag ratio, and RSC
penalizes the divergence from the sampler \citep{rsc2026}. \Cref{cor:exact} shows that these constraints imply a
small leak but also restrict movement inside the band where truncation is already exact; \method{} constrains only the
part that a refresh can remove.

\section{Discussion and Limitations}
\label{sec:discussion}

\paragraph{What a sampler-side signal cannot see.}
The prefix-shift term of \cref{thm:decomp} has a concrete empirical form. With a frozen sampler the trainer sometimes
learns to stop early: its own answers become three to four times shorter and mostly wrong, while on the sampler's
prefixes its stop probability stays within a few percent of the sampler's. The trainer has moved to prefixes the
sampler never visits, so every statistic computed on the sampler's samples, the leak included, stays flat
(\cref{app:collapse}). Only a refresh exposes the shift: a reason to bound the lag whatever the measured
divergence.

\paragraph{Limitations.}
The gate reacts to a sharpening and does not anticipate one. In two of the four 8B runs, centering sharpened the
trainer before the gate opened; one finished one point below SC+TIS on the same seed and the other 0.8 above
(\cref{tab:8b}). Neither gradient clipping nor two faster triggers, on the effective sample size and on the gradient
norm, prevented this; a gate that anticipates the sharpening is the natural next step.
Our experiments cover Qwen3 models from 0.6B to 8B parameters on arithmetic and competition mathematics, with a
binary reward and plain SGD. The refresh trigger is evaluated on Countdown at 0.6B and 1.7B, and its leak budget is not
yet validated at larger scale; the asynchronous MATH settings keep the pipeline's refresh schedule, where the benefit
of \method{} is that of centering with the gate.

\section{Conclusion}
\label{sec:conclusion}

The mismatch between sampler and trainer has two parts: the lag, which a refresh removes, and the engine
discrepancy, which survives every refresh. A single bias decomposition explains why existing
corrections fail when they treat the two alike, bounds what bounded reweighting can achieve, and shows that the leak
separates the two parts on data already in hand. \method{} turns this into a rule,
refresh when the lag leaks and reweight when the engine discrepancy grows, and attains the highest accuracy among all
corrections in all nine settings at no extra cost per step.

\section*{Impact Statement}

This paper studies the correctness and cost of reinforcement learning for language models whose rollouts come from
low-precision, asynchronous inference engines. Its results make such training more reliable and less expensive in
compute and energy. The work introduces no new model capabilities, datasets or applications, and its broader
consequences are those of more efficient language-model training in general.

\bibliography{refs}
\bibliographystyle{icml2026}

\newpage
\appendix
\onecolumn
\section{Proofs}
\label{app:proofs}

Throughout, a prefix is fixed, $q$ and $p$ are distributions on a finite vocabulary $\Vocab$, $S=\{v:q_v>0\}$,
$w_v=p_v/q_v$ (infinite off $S$), scores satisfy $\sum_v p_v s_v=0$, $\mu=\sum_vq_va_v$ and $\delta_v=a_v-\mu$, so
that $\sum_vq_v\delta_v=0$. The observed token is $y\sim q$ with a return $A$, $\E[A\mid y]=a_y$, and
$\gstar=\sum_vp_va_vs_v$.

\subsection{\Cref{thm:decomp}}
\label{app:seq}

\paragraph{Single prefix.}
$\E[\ghat_{f,c}]=\sum_vq_vf_v(a_v-b)s_v-c(\mu-b)\E_q[fs]=(1-c)(\mu-b)\E_q[fs]+\sum_vq_vf_v\delta_vs_v$. Since
$\sum_vp_vs_v=0$, $\gstar=\sum_vp_v\delta_vs_v=\sum_{v\in S}q_vw_v\delta_vs_v+\sum_{v\notin S}p_v\delta_vs_v$.
Subtracting gives the three terms. \qed

The identity holds exactly; we also verified it in double precision for all estimators of \cref{tab:taxonomy}.
Setting $c=1$ removes the first term for every $b$. Setting $c=0$ leaves a bias that is affine in $b$ with slope
$-\E_q[fs]$, which is non-zero whenever $f$ is truncated.

\paragraph{Whole responses.}
Let responses have length at most $T$ and reward $R\in[0,R_{\max}]$, let $d^\pi_t$ be the distribution of the prefix
$h_t$ under policy $\pi$, $Q^\pi(h,v)=\E_\pi[R\mid h,v]$, $a^q_v=Q^q(h,v)$ and $a^p_v=Q^p(h,v)$. The per-token
estimator samples from $q$ and uses the realized return, so $\E[A\mid h_t,y_t=v]=a^q_v(h_t)$. With
$\gstar_h=\sum_vp_v(h)a^p_v(h)s_v(h)$ and $\nabla J(p)=\sum_t\E_{d^p_t}[\gstar_h]$,
\begin{align*}
\E[\ghat]-\nabla J(p)
 &= \textstyle\sum_t\E_{d^q_t}\big[\Bias(h;a^q)\big]
 + \sum_t\E_{d^q_t}\big[\sum_vp_v(a^q_v-a^p_v)s_v\big]
 + \sum_t\big(\E_{d^q_t}-\E_{d^p_t}\big)\big[\gstar_h\big],
\end{align*}
where the first sum is terms I--III with values $a^q$, the second is the continuation shift (V) and the third the
prefix shift (IV); the identity follows by adding and subtracting $\E_{d^q_t}[\sum_vp_va^q_vs_v]$ and
$\E_{d^q_t}[\gstar_h]$. With $\varepsilon(h)=\TV(q(\cdot\mid h),p(\cdot\mid h))$ and $\varepsilon=\sup_h\varepsilon(h)$,
the simulation lemma gives $\TV(d^q_t,d^p_t)\le\sum_{t'<t}\E_{d^q_{t'}}[\varepsilon]$ and
$|a^q_v-a^p_v|\le R_{\max}(T-t)\,\varepsilon$, hence $\|\mathrm{IV}\|\le GT^2\varepsilon$ and
$\|\mathrm{V}\|\le\tfrac12 \bar sR_{\max}T^2\varepsilon$ with $G=\sup\|\gstar_h\|$ and $\bar s=\sup\|s\|$. \qed

\subsection{\Cref{thm:leak} and \cref{cor:exact}}

For centered estimators with full support terms included, the bias is $\Bias_f(\delta)=\sum_v(q_vf_v-p_v)\delta_vs_v$
(for $v\notin S$ the coefficient is $-p_v$). Fix $e$, write $\sigma_v=e^\top s_v$, $c_v=(q_vf_v-p_v)\sigma_v$ and
$W_f=\sup\{\sum_vc_v\delta_v:|\delta_v|\le D,\ \sum_vq_v\delta_v=0\}$.

\paragraph{Part 1.}
For $f=\min(w,C)$, $c_v=-\pos{p_v-Cq_v}\sigma_v$, which vanishes off $\Leakset$. Then $W_f\le D\sum_v|c_v|=D\Leak_C$.
For attainment, set $\delta_v=-D\,\mathrm{sgn}\,\sigma_v$ on $\Leakset$; the constraint requires
$\sum_{v\notin\Leakset}q_v\delta_v=-\sum_{v\in\Leakset}q_v\delta_v\in[-Dq(\Leakset),Dq(\Leakset)]$, which is feasible with
$|\delta_v|\le D$ on $\Vocab\setminus\Leakset$, where $c_v=0$, whenever $q(\Vocab\setminus\Leakset)\ge q(\Leakset)$. On
$\Leakset$, $q_v<p_v/C$, so $q(\Leakset)<1/C\le\tfrac12$ for $C\ge2$. \qed

\paragraph{Part 2.}
By linear-programming duality, $W_f=D\min_\lambda\sum_v|c_v-\lambda q_v|$. On $\Leakset$,
$q_vf_v-p_v\le-(p_v-Cq_v)<0$, so $|c_v-\lambda q_v|\ge(p_v-Cq_v)|\sigma_v|-|\lambda|q_v$ and
$W_f\ge D(\Leak_C-|\lambda^\star|q(\Leakset))$, where $\lambda^\star$ is a $q$-weighted median of $r_v=c_v/q_v$. Because
$q(\Vocab\setminus\Leakset)>\tfrac12$, the median lies between the extreme values of $r_v$ on $\Vocab\setminus\Leakset$,
where $w_v\le C$ and $f_v\in[0,C]$ give $|r_v|=|f_v-w_v||\sigma_v|\le C\max_v|\sigma_v|$. \qed

\paragraph{Part 3.}
On a finite vocabulary, $\pos{p_v-Cq_v}\downarrow p_v\mathbb 1\{q_v=0\}$ as $C\to\infty$. \qed

\begin{figure}[h]
\centering
\includegraphics[width=2.6in]{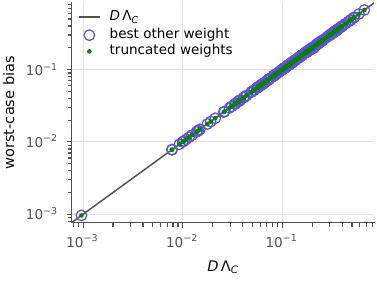}
\caption{Truncated weights attain the leak floor. Worst-case bias against $D\Leak_C$ on 200 random instances with
$C\in\{1.2,2,4\}$; in 198 of them the search over other bounded weights finds nothing below truncation.}
\label{fig:tight}
\end{figure}

\paragraph{Tightness.}
On 200 random instances, solving the inner problem exactly gives $W_{\min(w,C)}=D\Leak_C$ in every instance, and the
best of a random search over other bounded $f$ stays above $0.957\,D\Leak_C$ (\cref{fig:tight}).

\paragraph{\Cref{cor:exact}.}
If $\Lmass_C=0$ the bias of truncated weights is zero for every $\delta$ by Part 1. Conversely, if $p_v>Cq_v$ for some
$v$ and the scores span the space, some direction $e$ has $\Leak_C(e)>0$ and Part 1 gives a non-zero bias. For the
bounds, $\pos{p_v-Cq_v}\le\pos{p_v-q_v}$ for $C\ge1$, so $\Lmass_C\le\TV(p,q)$, and Pinsker's inequality applies in
both directions. \qed

\subsection{\Cref{prop:entropy}}

In logit space $s_v=e_v-p$ and $\nabla_zH=-u$. An estimator with expected update $\E[\ghat]=\sum_v\beta_vs_v$ moves the
logits by $\sgd\sum_v\beta_v(e_v-p)$, so to first order
\begin{equation*}
\Delta H=-\sgd\,u^\top\textstyle\sum_v\beta_v(e_v-p)=-\sgd\sum_v\beta_v\sigma_v,\qquad
\sigma_v=u_v-u^\top p=u_v-\Cov_p(p,\log p)=u^\top s_v ,
\end{equation*}
where $u^\top p=\sum_vp_v^2(\log p_v+H)=\Cov_p(p,\log p)$. Note $\sum_vp_v\sigma_v=0$.

On-policy, $\beta^{\mathrm{on}}_v=p_v(a_v-\mu_p)=p_v\delta_v-p_v(\mu_p-\mu)$. For SC, $\beta^{\mathrm{SC}}_v=q_v\delta_v$ by
the single-prefix identity with $c=1$, $f\equiv1$. Hence
$\beta^{\mathrm{SC}}_v-\beta^{\mathrm{on}}_v=(q_v-p_v)\delta_v+p_v(\mu_p-\mu)$ and, since $\sum_vp_v\sigma_v=0$,
\begin{equation*}
\Delta H_{\mathrm{SC}}-\Delta H_{\mathrm{on}}=-\sgd\textstyle\sum_v(q_v-p_v)\delta_v\sigma_v
=-\sgd\sum_vu_v(q_v-p_v)\delta_v-\sgd(\mu_p-\mu)\Cov_p(p,\log p),
\end{equation*}
using $\sum_v(q_v-p_v)\delta_v=-(\mu_p-\mu)$ for the second form. For SC+TIS,
$\beta_v=q_v\min(w_v,C)\delta_v=p_v\delta_v-\pos{p_v-Cq_v}\delta_v$, so
$\beta_v-\beta^{\mathrm{on}}_v=-\pos{p_v-Cq_v}\delta_v+p_v(\mu_p-\mu)$ and
\begin{equation*}
\Delta H_{\mathrm{SC+TIS}}-\Delta H_{\mathrm{on}}=\sgd\textstyle\sum_{v\in\Leakset}\pos{p_v-Cq_v}\delta_v\sigma_v ,
\end{equation*}
whose absolute value is at most $\sgd D\sum_v\pos{p_v-Cq_v}|u^\top s_v|=\sgd D\,\Leak_C(\nabla_zH)$. \qed
Both expressions match a finite SGD step to a relative error below $2\times10^{-4}$ on 200 random instances with
flatter samplers.

\paragraph{Sign of the centering bias.}
Since $p$ and $\log p$ are co-monotone, $\Cov_p(p,\log p)\ge0$, and the second term of
$\Delta H_{\mathrm{SC}}-\Delta H_{\mathrm{on}}$ is non-positive whenever $\mu_p\ge\mu$. The first term has no fixed
sign: a flatter sampler over-samples the rare tokens and under-samples the frequent ones, and the two groups enter
with opposite signs. We evaluated both terms on 120{,}000 random instances with a flatter sampler,
$q=\mathrm{softmax}(z/T)$ for $T\in\{1.3,2.5\}$, and values that increase with the trainer's probability (the indicator
of its top token, or $\log p$ rescaled to $[0,1]$). The first term is often positive and then opposes the second. The
sum is negative in every instance in which the trainer puts at least $0.8$ of its mass on one token, in 34--99.8\% of
the instances with a top probability between $0.5$ and $0.8$, and in 14--95\% of those below $0.5$, depending on $T$
and on the values. Centering therefore sharpens faster than on-policy learning once the trainer has concentrated, the
regime in which SC fails in \cref{sec:failures}, and need not do so early in training. The residual of SC+TIS is
non-negative in all 18{,}958 of these instances that have a non-empty leak set.

\subsection{\Cref{lem:split}}

For each $v$, $p_v-C_1C_2q_v=(p_v-C_1r_v)+C_1(r_v-C_2q_v)$, so
$\pos{p_v-C_1C_2q_v}\le\pos{p_v-C_1r_v}+C_1\pos{r_v-C_2q_v}$. Summing over $v$ gives the inequality. With $C_1=1$,
$\Lmass_1(p,r)=\TV(p,r)$. \qed

\subsection{Sampler-anchored penalties}
\label{app:anchor}

A penalty $\beta\KL(p\|q)$ has logit gradient $\partial\KL/\partial z_k=p_k(\log w_k-\KL(p\|q))$, so a gradient step
changes the entropy by $\Delta H_{\mathrm{pen}}=\sgd\beta\sum_vp_v^2(\log p_v+H)(\log w_v-\KL(p\|q))$. If the sampler is
flatter, $w$ is co-monotone with $p$, both factors are co-monotone with $p$, and Chebyshev's sum inequality gives
$\Delta H_{\mathrm{pen}}\ge0$. The contribution of the penalty to the entropy is non-negative at every step, whatever the reward, and its fixed
point $p^\star\propto q\,e^{A/\beta}$ is a tilt of the sampler. Under a lag the anchor moves with each refresh; under a
persistent engine discrepancy it is a fixed, flatter copy of the trainer. The tilt grows as $1/\beta$, so a smaller
coefficient lets the trainer move further from the sampler before the penalty binds. The formula matches a finite step to a
relative error of $1.3\times10^{-6}$ on 200 random instances.

\section{Computing the Leak from the Engine's Output}
\label{app:tail}

The engine returns, at each sampled position, the log-probabilities of its top-$K$ tokens $H$ (we use $K=32$). The
trainer's logits give $p_v$ for every $v$. On $H$ the leaked mass $\sum_{v\in H}\pos{p_v-Cq_v}$ is exact. Off $H$ we
treat the remaining vocabulary as one aggregated token with sampler mass $q_T=1-\sum_{v\in H}q_v$ and trainer mass
$p_T=1-\sum_{v\in H}p_v$, computed as a log-sum-exp over the trainer's logits off $H$; $\pos{p_T-Cq_T}$ is a lower bound
on the off-head leak by convexity. The centering expectation uses the same aggregation, which keeps it numerically
stable when the trainer is sharper than the sampler.

\section{Settings and Hyperparameters}
\label{app:settings}

\paragraph{Training.}
Every run updates all parameters of the model with plain SGD at learning rate $\sgd=0.01$ ($0.02$ in the
learning-rate experiment of \cref{sec:ablate}), without momentum, weight decay, warm-up or gradient clipping. A step
samples 64 prompts with 8 responses each at temperature 1. Rewards are binary; the advantage of a response is its
reward in $\{-1,+1\}$ minus the mean over its group of 8. The engine returns the log-probabilities of its top
$K=32$ tokens at every sampled position. One GPU hosts both the engine and the trainer: an RTX 5090 (32\,GB) at 0.6B
and 1.7B and an RTX PRO 6000 (96\,GB) at 4B and 8B; four of the sixteen 8B runs (seeds 2 and 3 of on-policy training
and of DLC) used a B200 (180\,GB). Configurations run four seeds on Countdown and at 8B and three on MATH at 1.7B and
4B, with two seeds for on-policy training at 4B and one for PG at 4B and 8B. RSC+TIS with $\beta=0.1$ on NVFP4-Async averages
its two complete seeds; the third was stopped at step 60 with an accuracy of 16.4\%. The RSC+TIS runs with
$\beta=0.01$ used an RTX PRO 6000.

\paragraph{Tasks and evaluation.}
Countdown asks for an arithmetic expression over four numbers that reaches a target; prompt and response share a
budget of 512 tokens. Runs last 100 steps on Stale-64 and 200 steps on the quantized settings, and are evaluated every
10 or 20 steps on 128 held-out problems with 4 sampled responses each. The MATH runs train on levels 3--5 of the
training split with a budget of 1536 tokens for 200 steps, and are evaluated every 20 steps on the first 256 problems
of MATH-500 with 2 sampled responses each. Evaluation loads the trainer's current weights into the engine at full
precision, samples at temperature 1 with a fixed seed, and restores the sampler afterwards. Reported accuracies
average the evaluations of the second half of training: steps 70--100 on Stale-64, 140--200 on the quantized
Countdown settings and 100--200 on MATH. A run that stays at zero reward is stopped and reported as a collapse.

\paragraph{Mismatch.}
The 5-bit sampler uses symmetric round-to-nearest weights with one scale per group of 128 input dimensions on every
linear layer. FP8-Async and NVFP4-Async load FP8 or NVFP4 weights into the engine with an FP8 KV cache and refresh the
sampler every four steps, so the lag is at most three updates. \Cref{tab:calib} gives the size of each mismatch.

\paragraph{Methods.}
TIS, SC+TIS and \method{} use the cap $C=2$. RSC+TIS adds the penalty $\beta\KL(p\|q)$, with the ratio inside the penalty capped at 2. We first used
$\beta=0.1$, the value of the gradient measurements of \citet[App.~A.1]{rsc2026}; \cref{tab:main} adds $\beta=0.01$,
the value of their training experiments, on every setting where $\beta=0.1$ was run. It improves RSC+TIS in every
column and leaves it below \method{} in every column. DLC masks a
token when its lag ratio exceeds $1.2$ (positive advantage) or leaves $[0.8,3]$ (negative advantage), and refreshes
the sampler by its own rule whenever the effective sample size of the lag ratio falls below $0.5$. \method{} uses $r=2$,
$\kappa_0=0.01$ and a moving average with decay $0.9$ for the gate, and the leak budget $\tau=0.01$ at 0.6B and
$\tau=0.03$ at 1.7B. The floor $\kappa_0$ separates the samplers with a wide margin: the divergence at a refresh is
below $0.004$ with a full-precision sampler and above $0.018$ with 5-bit or NVFP4 weights, while FP8 weights give
$0.006$ and leave the gate closed. On the asynchronous settings the sampler is refreshed on the fixed schedule of
the pipeline, so \method{} runs without the trigger there.

\paragraph{Refresh rules in \cref{tab:main}.}
In the Stale-64 and frozen columns SC+TIS is refreshed only at step 64 or never, and DLC refreshes by its own rule.
``+\,trigger'' adds the refresh trigger of \method{} to SC+TIS, and ``Sched.'' refreshes SC+TIS every 17 steps at 0.6B
and every 20 steps at 1.7B. The number of refreshes therefore differs between rows; \cref{fig:frontier} and
\cref{tab:abl-match} compare methods at equal counts.

\begin{table}[h]
\centering
\caption{Size of the mismatch in each setting, measured on the SC+TIS runs over the first 64 steps (frozen sampler)
or the first 40 steps (other settings) and averaged over seeds. ``At a refresh'' is the step right after the sampler
received the trainer's weights; ``before a refresh'' averages the last steps of a refresh interval (lags 59--63 for a
frozen sampler, 3--7 for lag 8, 1--3 for the asynchronous settings). The leaked mass uses $C=2$. The engine and lag
parts of the leak in \cref{tab:main} are the leaked mass at a refresh and its increase before the next refresh.}
\label{tab:calib}
\small
\begin{tabular}{llcccccc}
\toprule
 & & \multicolumn{3}{c}{At a refresh} & \multicolumn{3}{c}{Before a refresh} \\
\cmidrule(lr){3-5}\cmidrule(lr){6-8}
Setting & Model & $\KL(q\|p)$ & ESS & $\Lmass_C$ & $\KL(q\|p)$ & ESS & $\Lmass_C$ \\
\midrule
Stale-64 & 0.6B & $<$0.001 & 1.00 & 0.000 & 0.218 & 0.49 & 0.043 \\
Stale-64 & 1.7B & 0.001 & 1.00 & 0.000 & 0.277 & 0.35 & 0.045 \\
Quantized & 0.6B & 0.048 & 0.87 & 0.011 & -- & -- & -- \\
Quantized + lag 8 & 0.6B & 0.048 & 0.88 & 0.011 & 0.058 & 0.86 & 0.013 \\
Quantized + frozen & 0.6B & 0.043 & 0.90 & 0.009 & 0.178 & 0.56 & 0.041 \\
FP8-Async & 1.7B & 0.006 & 0.99 & 0.0004 & 0.006 & 0.99 & 0.0004 \\
NVFP4-Async & 1.7B & 0.040 & 0.86 & 0.008 & 0.042 & 0.86 & 0.008 \\
NVFP4-Async & 4B & 0.022 & 0.93 & 0.004 & 0.022 & 0.93 & 0.004 \\
NVFP4-Async & 8B & 0.026 & 0.91 & 0.005 & 0.026 & 0.89 & 0.005 \\
\bottomrule
\end{tabular}
\end{table}

\section{Ablations}
\label{app:ablations}

\paragraph{Gate ratio.}
\Cref{tab:abl-r} varies $r$ on the Quantized setting. A smaller ratio opens the gate earlier. The accuracy stays within
about one point and above centering alone (63.6); SC+TIS reaches 66.6.

\begin{table}[h]
\centering
\caption{Gate ratio $r$ on Quantized (0.6B). $r=1.5$ and $r=3$ were run on the first two seeds only; the last column
gives $r=2$ on the same two seeds.}
\label{tab:abl-r}
\small
\begin{tabular}{lcccc}
\toprule
 & $r=1.5$ & $r=2$ & $r=3$ & $r=2$, two seeds \\
\midrule
Seeds & 2 & 4 & 2 & 2 \\
Accuracy (\%) & 66.3 $\pm$ 1.2 & 67.5 $\pm$ 1.0 & 67.4 $\pm$ 1.9 & 68.1 $\pm$ 1.0 \\
Step at which the gate opens & 29, 31 & 53--71 & 76, 83 & 53, 57 \\
\bottomrule
\end{tabular}
\end{table}

\paragraph{Leak budget and matched refreshes.}
\Cref{tab:abl-tau} lists the points of \cref{fig:frontier}. Because centering alone moves the trainer faster than
SC+TIS, the same budget triggers more refreshes under \method{}. \Cref{tab:abl-match} therefore compares the two at
a matched number of refreshes, seed by seed: \method{} is ahead on all four seeds, by 2.9 points on average.

\begin{table}[h]
\centering
\caption{Refresh rules on Stale-64: mean number of refreshes in 100 steps and accuracy (\%). Four seeds per row.
The count includes the scheduled refreshes at steps 0 and 64.}
\label{tab:abl-tau}
\small
\begin{tabular}{lllcc}
\toprule
Model & Method & Refresh rule & Refreshes & Accuracy \\
\midrule
0.6B & On-policy (reference) & every step & 100 & 66.0 $\pm$ 1.0 \\
0.6B & SC+TIS & every 64 steps & 2 & 53.0 $\pm$ 5.2 \\
0.6B & SC+TIS & every 20 steps & 5 & 61.7 $\pm$ 1.9 \\
0.6B & SC+TIS & every 17 steps & 6 & 63.0 $\pm$ 1.2 \\
0.6B & SC+TIS & trigger, $\tau=0.02$ & 5.0 & 60.4 $\pm$ 2.3 \\
0.6B & SC+TIS & trigger, $\tau=0.01$ & 5.8 & 62.7 $\pm$ 1.4 \\
0.6B & SC+TIS & trigger, $\tau=0.005$ & 8.8 & 64.5 $\pm$ 0.9 \\
0.6B & \method{} (ours) & trigger, $\tau=0.02$ & 9.3 & 67.4 $\pm$ 0.8 \\
0.6B & \method{} (ours) & trigger, $\tau=0.01$ & 10.8 & 66.9 $\pm$ 1.1 \\
0.6B & \method{} (ours) & trigger, $\tau=0.005$ & 11.0 & 65.1 $\pm$ 2.1 \\
\midrule
1.7B & On-policy (reference) & every step & 100 & 72.1 $\pm$ 1.1 \\
1.7B & SC+TIS & every 20 steps & 5 & 71.4 $\pm$ 0.2 \\
1.7B & SC+TIS & trigger, $\tau=0.03$ & 5.5 & 69.3 $\pm$ 1.0 \\
1.7B & \method{} (ours) & trigger, $\tau=0.03$ & 14.5 & 71.6 $\pm$ 3.4 \\
\bottomrule
\end{tabular}
\end{table}

\begin{table}[h]
\centering
\caption{Matched refreshes on Stale-64 (0.6B): accuracy (\%) of each seed, with the number of refreshes in
parentheses.}
\label{tab:abl-match}
\small
\begin{tabular}{lccccc}
\toprule
 & seed 0 & seed 1 & seed 2 & seed 3 & mean \\
\midrule
\method{} (ours), $\tau=0.02$ & 66.3 (8) & 67.9 (9) & 67.2 (10) & 68.0 (10) & 67.4 (9.3) \\
SC+TIS + trigger, $\tau=0.005$ & 65.2 (8) & 65.0 (9) & 63.1 (8) & 64.6 (10) & 64.5 (8.8) \\
Difference & $+1.1$ & $+2.9$ & $+4.1$ & $+3.4$ & $+2.9$ \\
\bottomrule
\end{tabular}
\end{table}

\paragraph{Learning rate.}
\Cref{tab:abl-lr} repeats Stale-64 at twice the learning rate with every threshold and schedule unchanged. The
trigger fires about twice as often for SC+TIS and its distance to on-policy training shrinks from 5.6 to 3.4 points;
the fixed schedule cannot react and its distance grows from 4.3 to 7.2. \method{} refreshes 26.5 times and ends 2.3
points below on-policy training, against 0.9 above at the original learning rate.

\begin{table}[h]
\centering
\caption{Stale-64 (0.6B) at two learning rates with unchanged thresholds: accuracy (\%) and, in parentheses, the
mean number of refreshes in 100 steps. Four seeds per cell.}
\label{tab:abl-lr}
\small
\begin{tabular}{lcc}
\toprule
 & $\sgd=0.01$ & $\sgd=0.02$ \\
\midrule
On-policy (reference) & 66.0 $\pm$ 1.0 (100) & 70.4 $\pm$ 0.8 (100) \\
SC+TIS, refresh every 20 steps & 61.7 $\pm$ 1.9 (5) & 63.2 $\pm$ 4.8 (5) \\
SC+TIS + trigger, $\tau=0.02$ & 60.4 $\pm$ 2.3 (5.0) & 67.0 $\pm$ 2.2 (9.3) \\
\method{} (ours), $\tau=0.01$ & 66.9 $\pm$ 1.1 (10.8) & 68.1 $\pm$ 2.3 (26.5) \\
\bottomrule
\end{tabular}
\end{table}

\begin{figure}[h]
\centering
\includegraphics[width=4.6in]{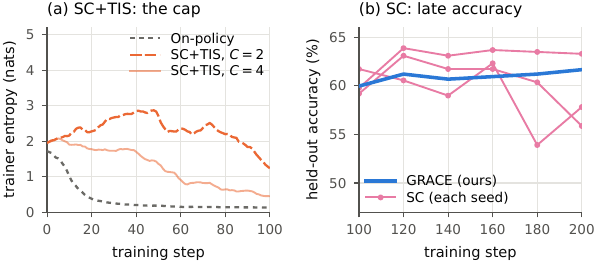}
\caption{The two entropy biases of \cref{prop:entropy} in training (NVFP4-Async, 1.7B). (a) A larger cap shrinks the
leak and removes the early entropy rise of SC+TIS. (b) SC seed by seed over the second half of training, against the
mean of \method{}.}
\label{fig:mech}
\end{figure}

\paragraph{Cap.}
\Cref{tab:abl-c} raises the cap of SC+TIS from 2 to 4. The larger cap helps only with NVFP4 rollouts, where it removes
the early rise of the entropy (\cref{fig:mech}a), and it stays 2.5 points below \method{} there. \Cref{fig:mech}b
shows the other side of the trade: without truncation, two of the three SC runs lose accuracy late in training.

\begin{table}[h]
\centering
\caption{Cap $C$ of SC+TIS: accuracy (\%). Four seeds on the Countdown settings, three on NVFP4-Async.}
\label{tab:abl-c}
\small
\begin{tabular}{lccc}
\toprule
 & Stale-64 (0.6B), with trigger & Quantized (0.6B) & NVFP4-Async (1.7B) \\
\midrule
SC+TIS, $C=2$ & 62.7 $\pm$ 1.4 & 66.6 $\pm$ 0.5 & 56.5 $\pm$ 3.3 \\
SC+TIS, $C=4$ & 62.1 $\pm$ 2.6 & 66.7 $\pm$ 0.4 & 58.4 $\pm$ 1.2 \\
\method{} (ours, $C=2$) & 66.9 $\pm$ 1.1 & 67.5 $\pm$ 1.0 & 60.9 $\pm$ 0.3 \\
\bottomrule
\end{tabular}
\end{table}

\paragraph{Signal of the gate.}
The gate of \cref{sec:method} combines two signals, and each alone fails in one setting (\cref{tab:abl-gate}). The
divergence averaged over all steps grows under pure lag as well: on Stale-64 it would open the gate at step 2, which
turns \method{} into SC+TIS with the trigger. The divergence at refresh steps alone ignores the lag and opens the
gate 16 steps later on average under a frozen quantized sampler, which costs three points. The final rule uses the
refresh-step divergence only to decide whether an engine discrepancy exists and the all-step average to decide
when to switch. Replayed on the logged divergences it makes the decisions of the better signal in every run, and two
further seeds run with the final rule confirm it: 65.4 and 66.0 on Stale-64 against 63.8 and 63.1 for SC+TIS with the
trigger, and 67.7 and 67.6 on Quantized + frozen against 65.3 and 66.2.

\begin{table}[h]
\centering
\caption{Signal of the gate: accuracy (\%), with the steps at which the gate opened in parentheses. Four seeds on
the Countdown settings, three on NVFP4-Async. $^{\ast}$Decisions replayed on the logged divergences: the gate opens
at step 2 (all steps) or never (refresh steps), so the runs are those of SC+TIS with the trigger or of centering with
the trigger.}
\label{tab:abl-gate}
\small
\begin{tabular}{lcccc}
\toprule
Signal & Stale-64 (0.6B) & Quantized + lag 8 & Quantized + frozen & NVFP4-Async (1.7B) \\
\midrule
All steps & 62.7 $\pm$ 1.4$^{\ast}$ & 67.5 $\pm$ 1.4 (23--46) & 66.6 $\pm$ 0.7 (26--33) & 60.9 $\pm$ 0.3 (47--62) \\
Refresh steps & 66.9 $\pm$ 1.1$^{\ast}$ & 67.0 $\pm$ 1.4 (32--40) & 63.5 $\pm$ 3.8 (41--53) & 60.4 $\pm$ 1.0 (36--60) \\
\bottomrule
\end{tabular}
\end{table}

\paragraph{Ratio clipping in DLC.}
DLC clips the lag ratio on the sampled token and on the top-$K$ tokens of its centering expectation. At 4B and 8B we
extend the clip to the aggregated off-head token of \cref{app:tail}, whose coefficient is otherwise unbounded. At
1.7B the two variants agree: 60.8 $\pm$ 0.3 with NVFP4 rollouts against 60.7 $\pm$ 1.3 with the extended clip. At 4B
the variant without it produced single-step gradient norms above 180 and collapsed within 40 steps on the one seed
we ran. Every column of \cref{tab:main} therefore reports the stronger variant of DLC: the extended clip at 4B and 8B
and the original runs at 1.7B.

\begin{table}[h]
\centering
\caption{NVFP4-Async at 8B: held-out accuracy (\%) of every seed, averaged over the second half of training.
\Cref{tab:main} reports the median. In seeds 0 and 3 of \method{} the trainer sharpened before the gate opened
(\cref{sec:discussion}).}
\label{tab:8b}
\small
\begin{tabular}{lcccccc}
\toprule
 & seed 0 & seed 1 & seed 2 & seed 3 & mean $\pm$ s.d. & median \\
\midrule
On-policy (reference) & 77.2 & 75.8 & 75.3 & 76.0 & 76.1 $\pm$ 0.8 & 75.9 \\
SC+TIS & 75.8 & 76.6 & 76.3 & 75.9 & 76.2 $\pm$ 0.3 & 76.1 \\
DLC & 77.0 & 76.4 & 77.1 & 76.6 & 76.8 $\pm$ 0.4 & 76.8 \\
\method{} (ours) & 74.9 & 77.7 & 77.7 & 76.8 & 76.8 $\pm$ 1.4 & 77.2 \\
\bottomrule
\end{tabular}
\end{table}

\section{Paired Comparisons}
\label{app:sig}

\Cref{tab:sig} compares \method{} with the two corrections that run in every column of \cref{tab:main}. Runs are
paired by seed index, and the accuracies are the unrounded second-half means behind \cref{tab:main} (the mean also at
8B). The intervals use the $t$ distribution over three or four seed differences, so they are wide in single settings.
Pooled over the nine settings with a sign-flip permutation test on the seed differences (settings weighted equally),
\method{} is ahead of SC+TIS on 29 of 33 pairs and of DLC on 28 (mean differences $+4.5$ and $+4.4$ points, both
$p<10^{-4}$). Over the four asynchronous settings alone the difference to SC+TIS is $+1.7$ points ($p=0.01$, 11 of 13
pairs) and the difference to DLC is $+0.3$ points ($p=0.28$, 8 of 13 pairs): on these settings \method{} and DLC are
statistically indistinguishable in accuracy. The three NVFP4 settings kept the per-problem evaluation records of
every run; resampling seeds and the 256 evaluation problems jointly there gives $+2.20$ points over SC+TIS (95\%
interval $[+0.98,+3.55]$) and $+0.28$ over DLC ($[-0.61,+1.18]$). At 8B the methods did not share hardware for
every seed, so the pairing there matches the seed index only.

\begin{table}[h]
\centering
\caption{Paired differences in accuracy (points) between \method{} (ours) and the two strongest baselines: mean over
seeds, 95\% $t$ interval, and the number of seeds on which \method{} is ahead.}
\label{tab:sig}
\small
\begin{tabular}{lc ccc ccc}
\toprule
 & & \multicolumn{3}{c}{\method{} $-$ SC+TIS} & \multicolumn{3}{c}{\method{} $-$ DLC} \\
\cmidrule(lr){3-5}\cmidrule(lr){6-8}
Setting & Seeds & mean & 95\% interval & ahead & mean & 95\% interval & ahead \\
\midrule
Stale-64 (0.6B) & 4 & $+13.9$ & $[+4.7,\,+23.2]$ & 4/4 & $+14.6$ & $[+8.8,\,+20.4]$ & 4/4 \\
Stale-64 (1.7B) & 4 & $+9.0$ & $[-14.3,\,+32.3]$ & 3/4 & $+5.5$ & $[-2.5,\,+13.5]$ & 4/4 \\
Quantized (0.6B) & 4 & $+1.0$ & $[-1.2,\,+3.1]$ & 3/4 & $+4.9$ & $[+2.2,\,+7.6]$ & 4/4 \\
Quantized + lag 8 & 4 & $+2.2$ & $[-0.2,\,+4.5]$ & 4/4 & $+7.0$ & $[+5.0,\,+9.0]$ & 4/4 \\
Quantized + frozen & 4 & $+7.6$ & $[+3.8,\,+11.4]$ & 4/4 & $+6.2$ & $[+4.3,\,+8.1]$ & 4/4 \\
FP8-Async (1.7B) & 3 & $+0.2$ & $[-4.0,\,+4.5]$ & 2/3 & $+0.5$ & $[-3.3,\,+4.3]$ & 2/3 \\
NVFP4-Async (1.7B) & 3 & $+4.4$ & $[-3.1,\,+11.9]$ & 3/3 & $+0.1$ & $[-1.1,\,+1.4]$ & 1/3 \\
NVFP4-Async (4B) & 3 & $+1.6$ & $[+0.7,\,+2.4]$ & 3/3 & $+0.7$ & $[-1.3,\,+2.7]$ & 2/3 \\
NVFP4-Async (8B) & 4 & $+0.6$ & $[-1.1,\,+2.4]$ & 3/4 & $+0.0$ & $[-2.4,\,+2.4]$ & 3/4 \\
\bottomrule
\end{tabular}
\end{table}

\section{Wall-Clock Comparison}
\label{app:walltime}

Low-precision engines generate faster, so a fixed time budget buys more steps than on-policy training with a
full-precision sampler. \Cref{tab:wall} fixes the budget at the time SC+TIS needs for 200 steps and averages, for each
method, the evaluations that fall into the second half of that budget. On FP8-Async the distance between SC+TIS and
on-policy training shrinks from 1.1 to 0.6 points. On NVFP4-Async \method{} finishes all 200 steps inside the budget
and is one point above on-policy training, which completes 175. Evaluations are 20 steps apart, so these numbers
are coarse.

\begin{table}[h]
\centering
\caption{Equal wall-clock comparison at 1.7B: steps completed inside the budget (18{,}265 seconds on FP8-Async,
19{,}692 on NVFP4-Async) and accuracy (\%) over the second half of the budget, next to the accuracy over steps
100--200. Three seeds.}
\label{tab:wall}
\small
\begin{tabular}{lcccccc}
\toprule
 & \multicolumn{3}{c}{FP8-Async} & \multicolumn{3}{c}{NVFP4-Async} \\
\cmidrule(lr){2-4}\cmidrule(lr){5-7}
 & steps & equal time & equal steps & steps & equal time & equal steps \\
\midrule
On-policy (reference) & 161 & 59.9 $\pm$ 0.9 & 60.5 $\pm$ 0.4 & 174--175 & 60.1 $\pm$ 0.7 & 60.5 $\pm$ 0.4 \\
TIS & 200 & 59.6 $\pm$ 0.8 & 59.2 $\pm$ 0.9 & 200 & 57.9 $\pm$ 1.4 & 57.6 $\pm$ 1.0 \\
SC+TIS & 193--200 & 59.3 $\pm$ 0.6 & 59.4 $\pm$ 0.6 & 194--200 & 56.7 $\pm$ 3.9 & 56.5 $\pm$ 3.3 \\
DLC & 165--171 & 58.3 $\pm$ 0.9 & 59.1 $\pm$ 0.5 & 184--189 & 60.7 $\pm$ 0.3 & 60.8 $\pm$ 0.3 \\
\method{} (ours) & 192--199 & 59.2 $\pm$ 1.3 & 59.6 $\pm$ 1.2 & 200 & 61.1 $\pm$ 0.5 & 60.9 $\pm$ 0.3 \\
\bottomrule
\end{tabular}
\end{table}

\section{Length Collapse under a Frozen Sampler}
\label{app:collapse}

\Cref{tab:collapse} follows one run through a collapse of the response length. Between steps 20 and 43 the sampler
is frozen and everything measured on its samples stays in its usual range: reward, length, leaked mass, divergence
and gradient norm. Over the same steps the trainer's own responses, seen only at evaluation, shrink from 244 to 122
tokens and its accuracy falls from 64.1 to 37.5. The trigger fires at step 43, when the leaked mass first exceeds
$\tau$. The refresh at step 44 makes the collapse visible: the sampler now produces responses of 76 tokens with a
reward of 0.20, and the gradient norm jumps to 9.0. Four steps and one more refresh later the length and the reward
are back. In two further runs that logged it, the trainer's probability of ending the response, evaluated on the
sampler's prefixes, stayed within 4\% of the sampler's throughout such a collapse, the same as before it: the trainer
has moved to prefixes that the sampler does not visit.

\begin{table}[h]
\centering
\caption{One length collapse on Stale-64 at 1.7B (SC+TIS with the leak trigger, $\tau=0.03$, gradient norm clipped
at 1; the norm shown is before clipping). The left block is measured on the sampler's responses, the right block on
the trainer's own responses at evaluation.}
\label{tab:collapse}
\small
\begin{tabular}{rrcccccccc}
\toprule
 & & \multicolumn{6}{c}{Sampler's responses} & \multicolumn{2}{c}{Trainer's responses} \\
\cmidrule(lr){3-8}\cmidrule(lr){9-10}
Step & Lag & reward & length & $\Lmass_C$ & $\KL(q\|p)$ & ESS & grad.\ norm & accuracy (\%) & length \\
\midrule
20 & 6 & 0.62 & 267 & 0.019 & 0.057 & 0.77 & 0.44 & 64.1 & 244 \\
30 & 16 & 0.56 & 278 & 0.030 & 0.090 & 0.48 & 0.35 & 46.3 & 197 \\
40 & 26 & 0.53 & 281 & 0.026 & 0.081 & 0.57 & 0.30 & 37.5 & 122 \\
43 & 29 & 0.62 & 269 & 0.036 & 0.115 & 0.27 & 0.35 & & \\
44 & 0 & 0.20 & 76 & 0.000 & 0.001 & 1.00 & 8.99 & & \\
47 & 3 & 0.15 & 90 & 0.031 & 0.296 & 0.20 & 0.69 & & \\
48 & 0 & 0.48 & 258 & 0.000 & 0.001 & 1.00 & 0.37 & & \\
50 & 2 & 0.48 & 266 & 0.003 & 0.011 & 0.98 & 0.37 & 62.3 & 251 \\
\bottomrule
\end{tabular}
\end{table}

\end{document}